\pdfoutput=1
\documentclass{article}
\usepackage{microtype}
\usepackage{graphicx}
\usepackage{caption}
\usepackage{booktabs}
\usepackage[hyperfootnotes=false]{hyperref}
\usepackage{preprint}
\hypersetup{
  pdftitle={FlowTether: Online Policy Distillation for Flow-Matching Vision-Language-Action Models under Nested Drift},
  pdfauthor={Jingliang Gu},
  pdfsubject={}
}
\usepackage{amsmath,amssymb,mathtools}
\usepackage[capitalize,noabbrev]{cleveref}

\preprinttitlerunning{FlowTether: Online Policy Distillation under Nested Drift}
\newcommand{\obs}{\mathbf{o}}
\newcommand{\act}{\mathbf{a}}
\newcommand{\x}{\mathbf{x}}
\newcommand{\eps}{\boldsymbol{\epsilon}}
\newcommand{\Lvel}{\mathcal{L}_{\mathrm{vel}}}
\newcommand{\Lact}{\mathcal{L}_{\mathrm{act}}}
\newcommand{\Rdec}{R_{\mathrm{decay}}}
\DeclareMathOperator{\MSE}{MSE}
\DeclareMathOperator{\sg}{sg}

\begin{document}
\twocolumn[
  \preprinttitle{FlowTether: Online Policy Distillation for Flow-Matching\texorpdfstring{\\}{}
    Vision-Language-Action Models under Nested Drift}
  \begin{preprintauthorlist}
    \preprintauthor{Jingliang Gu}{njust}
  \end{preprintauthorlist}
  \preprintaffiliation{njust}{Nanjing University of Science and Technology}
  \preprintkeywords{Online policy distillation, flow matching, robot learning}
  \vskip 0.3in
]
\printAffiliationsAndNotice{}

\begin{abstract}
Online policy distillation transfers manipulation skills from large vision-language-action (VLA) teachers into compact students during interaction, yet flow-matching VLAs suffer from nested drift across two coupled clocks: local errors in the inner continuous-time denoising loop compound across multi-step integration and cascade through the outer physical control loop into state drift and stalled rollouts. We propose \textbf{FlowTether}, an online policy distillation framework that pairs dual-scale continuous supervision with regulated rollout collection without modifying the student architecture or native multi-step sampler. Within each recorded decision, FlowTether matches student and teacher velocities at continuous times sampled uniformly across every Euler interval and complements this with shared-noise full-chain action alignment. Across rounds, cosine-decayed teacher intervention stabilizes early long-horizon rollouts, while causal timeout-tail truncation removes repetitive failed segments. Evaluated autonomously without teacher intervention, FlowTether raises
SmolVLA-0.45B from 81.15\% to 97.30\% on LIBERO, matching the 3.35B $\pi_{0.5}$
teacher, from 2.534 to 4.514 on unseen CALVIN-D, recovering 95.6\% of teacher
performance, and from 61.7\% to 80.0\% across three real-world AgileX Piper
tasks. It also scales to SmolVLA-0.24B and reduces peak inference memory by
$7.7\times$ to $19.2\times$ with zero deployment overhead.
\end{abstract}

\suppressfloats[t]
\begin{figure}[t]
  \centering
  \includegraphics[width=\columnwidth]{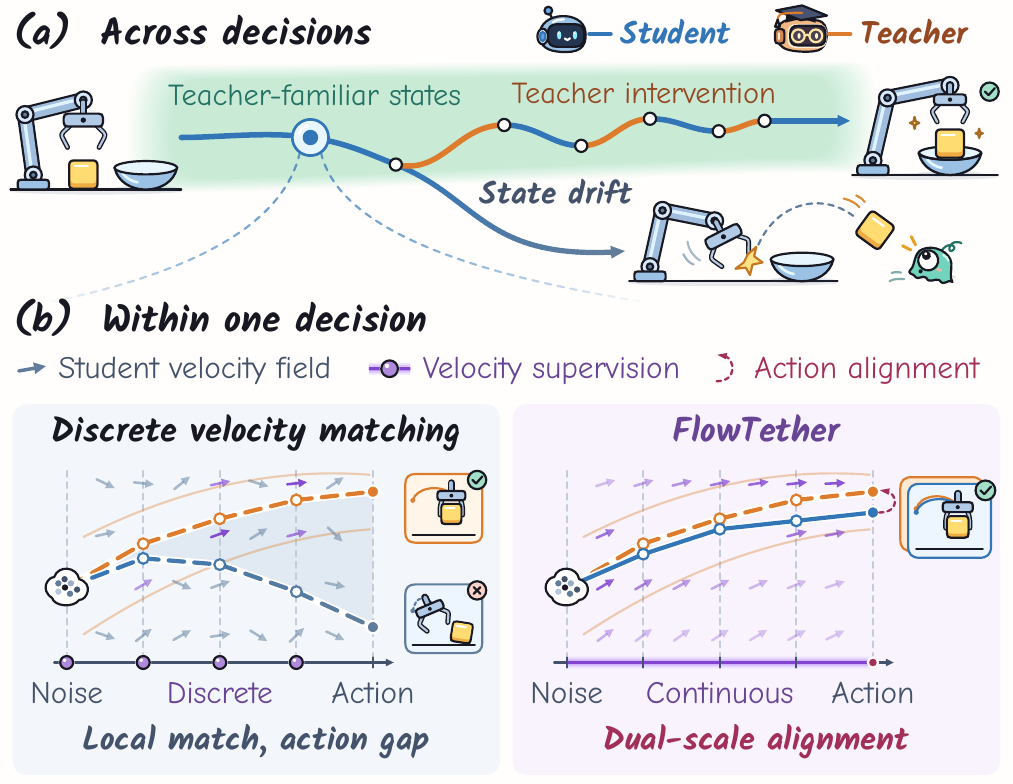}
  \caption{\textbf{Drift across and within decisions.}
    (a) The teacher can guide the student back to familiar states (green).
    (b) To limit action drift, FlowTether matches velocities between solver
    steps and aligns final actions.}
  \label{fig:drift}
\end{figure}

\section{Introduction}
\label{sec:intro}

Flow-matching vision-language-action models (VLAs) generate robot actions by
integrating a learned continuous-time denoising velocity field over multiple
steps \citep{pi2025pi05,shukor2025smolvla}. Because large VLAs remain costly to
deploy on resource-constrained robots, online policy distillation offers
a direct route to compress closed-loop skills from a frozen teacher into a
compact student during interaction. Unlike online distillation for
autoregressive language models, which aligns single-step discrete token
distributions in open-ended text, flow-matching VLAs operate under two nested,
tightly coupled loops across two clocks: an inner loop integrates a continuous
velocity field into a physical action over denoising time, while an outer loop
executes that action in an irreversible physical environment over control time.
Transferring manipulation skills without altering the student's architecture or
native multi-step sampler requires confronting nested drift across both loops.

Recent online policy distillation methods for flow-matching VLAs supervise the
inner denoising loop by matching the teacher's instantaneous velocity at
discrete solver nodes \citep{ni2026multiteacher,lv2026vlamopd}. Yet a flow-matching
policy learns a velocity field over continuous denoising time, whereas the
integration grid only specifies where the sampler queries that field at
inference. Constraining the student solely at $N$ isolated solver nodes leaves
the continuous intervals between steps unsupervised, allowing the student to fit
finite snapshots while distorting the surrounding vector field. \emph{Why should distillation queries
remain locked to the discrete integration grid used at inference?} Under the
same teacher query budget, sampling continuously along the recorded denoising
trace turns isolated point constraints into continuous-time supervision across
every interval of the underlying velocity field.

A deeper structural tension separates local velocity supervision from physical
action execution. Velocity matching evaluates student and teacher on shared,
fixed intermediate states, never confronting how local velocity errors
accumulate along the student's own autonomous integration chain into action
drift (\cref{fig:drift}b). Conversely, supervising only the terminal action
invites the opposite failure mode: opposing velocity errors across steps can
cancel in the multi-step sum, letting a student match the teacher's action at
one fixed step count while hiding a brittle velocity field underneath. Neither
scale alone transfers reliable action generation; faithful distillation must
constrain both the continuous local field and the outcome of autonomous
multi-step integration.

These inner-loop errors compound quickly in the outer physical control loop
(\cref{fig:drift}a). When a compact student's behavior differs markedly from
the teacher's, its actions can push the environment outside the
teacher-familiar states where supervision remains reliable. On such drifted
states, degraded teacher targets worsen the student, producing more erratic
actions that drive the environment further off course, causing severe early
regression and stalling progress toward later task stages. Meanwhile, failed episodes that stall until timeout fill the update
pool with long tails of repetitive or drifted decisions. Stabilizing online
distillation therefore requires keeping early rollouts in recoverable states
toward later task stages while curbing the share of stalled timeout tails.

We introduce \textbf{FlowTether}, an online policy distillation framework that
counters nested drift across both coupled loops. Within each recorded decision,
FlowTether pairs continuous velocity supervision between solver nodes with
full-chain action alignment; across rounds, it regulates trajectory collection
and filters stalled tails before each update, keeping the student's native
architecture and sampler unchanged for zero-overhead autonomous deployment.

\begingroup
\makeatletter\@beginparpenalty=10000\makeatother
\vspace{4pt}\noindent\textbf{Contributions.}\par\nopagebreak\vspace{-2pt}
\begin{itemize}
  \setlength{\itemsep}{2pt}
  \setlength{\parskip}{0pt}
  \item \textbf{Diagnosis of nested drift.}
    We characterize nested drift in flow-matching VLA distillation: inside
    decisions, discrete grids leave continuous intervals unconstrained, local
    velocity matching misses accumulated action drift, and terminal action
    supervision alone invites cross-step error cancellation; across decisions,
    these errors push rollouts outside teacher-familiar states.
  \item \textbf{Dual-scale continuous supervision.}
    From each recorded decision, FlowTether treats Euler steps as line
    segments, matches velocities at one uniform continuous point per interval
    at no extra velocity-query cost, and aligns terminal actions from shared
    noise by backpropagating through all $N$ student steps, curbing both
    action drift and cross-step cancellation.
  \item \textbf{Closed-loop rollout regulation.}
    Cosine-decayed teacher intervention guides early rollouts into recoverable
    task stages and supplies teacher traces, while causal timeout-tail
    truncation caps timed-out segments at the mean past success length without
    altering rollout execution.
  \item \textbf{Empirical gains.}
    Autonomously, FlowTether lifts SmolVLA-0.45B from 81.15\% to 97.30\% on
    LIBERO, from 2.534 to 4.514 on unseen CALVIN-D, and from 61.7\% to 80.0\%
    on real-world AgileX Piper tasks, while scaling to SmolVLA-0.24B and
    cutting peak inference memory by $7.7\times$ to $19.2\times$, backed by
    ablations and trajectory diagnostics.
\end{itemize}
\endgroup

\section{Related Work}
\label{sec:related}

\paragraph{Flow-matching and lightweight VLAs.}
Continuous denoising policies model multimodal robot actions through iterative
refinement, from Diffusion Policy \citep{chi2023diffusion} to policies built on
flow matching \citep{lipman2023flow} and rectified flow \citep{liu2023flow},
which integrate continuous-time velocity fields via ordinary differential
equations (ODEs). Large VLAs such as OpenVLA \citep{kim2024openvla}, $\pi_0$
\citep{black2024pi0}, and $\pi_{0.5}$ \citep{pi2025pi05} scale robotic control
across embodiments and instructions, with $\pi_0$ and $\pi_{0.5}$ adopting
flow-matching action experts. Compact models such as SmolVLA
\citep{shukor2025smolvla} reduce deployment cost with smaller backbones and
action experts, motivating distillation that bridges the closed-loop gap
without enlarging the inference footprint.

\paragraph{Online policy distillation and interactive imitation.}
Interactive imitation mitigates compounding covariate shift by querying an
expert on student-visited states, starting with DAgger
\citep{ross2011reduction}. For language models, on-policy distillation such as
GKD \citep{agarwal2024gkd} trains students on self-generated sequences with
teacher feedback, operating on single-step discrete tokens instead of
continuous multi-step action generation. Concurrent VLA methods adapt online
distillation to different settings: Multi-Teacher OPD
\citep{ni2026multiteacher} and VLA-MOPD \citep{lv2026vlamopd} consolidate
multiple specialist teachers via velocity matching at discrete solver nodes,
leaving continuous intervals and integration drift unconstrained, whereas PAD
\citep{jing2026pad} learns from heterogeneous black-box teachers via action
supervision and offline general-skill replay. FlowTether instead targets nested
drift under a white-box flow-matching teacher, pairing continuous off-grid
velocity matching with full-chain action alignment from shared noise and
regulating online rollouts via decayed teacher intervention and causal
timeout-tail truncation without offline replay.

\paragraph{Distilling multi-step flow and diffusion policies.}
A separate line compresses sampling steps offline by changing the generative
objective or sampler, including progressive distillation
\citep{salimans2022progressive}, consistency models \citep{song2023consistency},
and consistency policies \citep{prasad2024consistency}. For VLAs, concurrent
FastOPD \citep{oh2026fastopd} combines online distillation with an auxiliary
adapter for two-step generation. FlowTether keeps the student's native
architecture and multi-step sampler intact for zero-overhead deployment, while
preserving a straight velocity field aligned with the teacher that supports
step reduction without retraining (\cref{sec:exp_diagnostics}).

\section{Method}
\label{sec:method}

\begin{figure*}[t]
  \centering
  \includegraphics[width=0.91\textwidth]{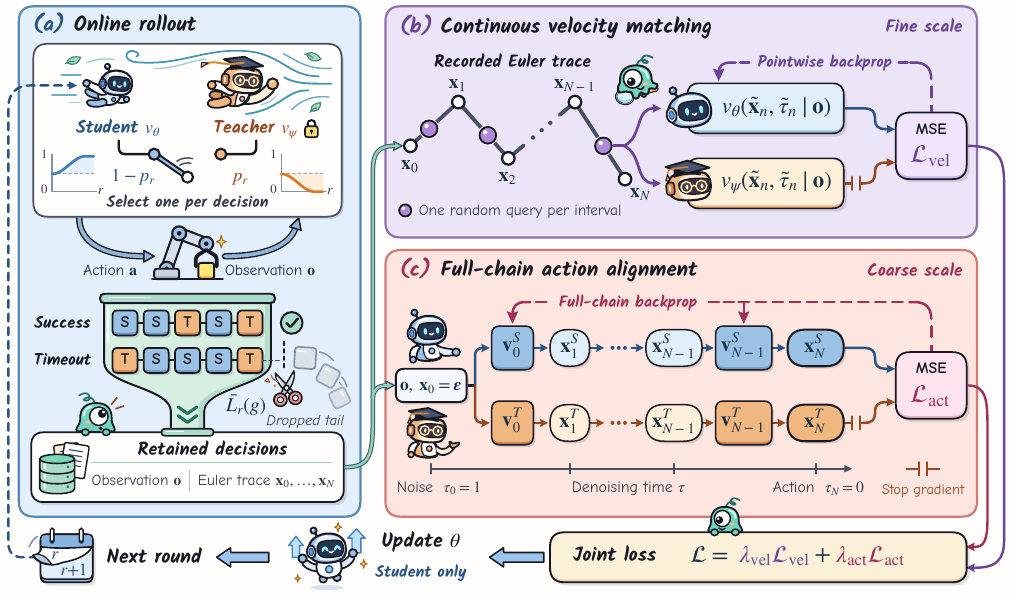}
  \caption{\textbf{Overview of FlowTether.}
    (a) Progressive teacher-decay rollout collects control decisions and causal
    adaptive timeout-tail truncation trims stalled tails before forming the
    round pool.
    (b) Continuous velocity matching samples one interior point per Euler
    interval along the piecewise-linear recorded trace; each query
    differentiates through a single student field evaluation. (c) Starting from
    the same observation and raw noise, student and teacher integrate
    independently and align their terminal actions with gradients
    backpropagated through all $N$ student steps. Double bars denote
    stop-gradient.}
  \label{fig:framework}
\end{figure*}

FlowTether addresses the nested drift of online policy distillation for
flow-matching VLAs by coupling dual-scale continuous supervision for the inner
denoising loop with regulated rollout collection for the outer control loop
(\cref{fig:framework}). Below, we formalize native multi-step action generation
(\cref{sec:overview}), derive the continuous velocity and full-chain action
objectives (\cref{sec:dual}), and specify the online collection, truncation,
and round update rules (\cref{sec:rollout}).

\subsection{Problem Formulation and Overview}
\label{sec:overview}

At each control decision, a policy maps an observation $\obs$ comprising camera
images, proprioceptive state, and a language instruction to an action $\act$
executed before the next replanning step, while $\obs$ remains fixed throughout
denoising.

A flow-matching policy parameterizes a continuous-time denoising velocity field
$v(\x,\tau\mid\obs)$ over denoising time $\tau\in[0,1]$, transporting noise at
$\tau=1$ to an action at $\tau=0$. Let $v$ denote the velocity field of the
acting policy. Its native sampler draws initial noise
$\x_0=\eps\sim\mathcal{N}(\mathbf{0},\mathbf{I})$ and takes $N$ uniform Euler
steps over grid nodes $\tau_n=1-n/N$ for $n=0,\ldots,N$, applying for
$n=0,\ldots,N-1$:
\begin{equation}
  \x_{n+1}=\x_n-\frac{1}{N}v(\x_n,\tau_n\mid\obs).
  \label{eq:euler}
\end{equation}
The terminal state $\x_N$ forms the predicted action $\act$. We denote this
$N$-step rollout operator by $\act=\Phi_N(v,\eps\mid\obs)$ and store the
decision record $(\obs,\x_0,\ldots,\x_N)$, where $\x_0=\eps$.

Across training rounds, the student $v_\theta$ learns from decision records
collected by both itself and the frozen teacher $v_\psi$. We assume a shared
normalized action coordinate system with compatible noise dimensions and query
access to $v_\psi(\x,\tau\mid\obs)$ at arbitrary intermediate states and times.

\subsection{Dual-Scale Continuous Supervision}
\label{sec:dual}

A recorded decision $(\obs,\x_0,\ldots,\x_N)$ supports supervision at two
distinct scales. Velocity matching evaluates student and teacher at identical
intermediate states along the recorded denoising trace, whether produced by
the student or by the teacher. Action alignment fixes only the observation
$\obs$ and initial noise $\eps$, allowing each policy to integrate along its
own multi-step trajectory before comparing their final actions.

\paragraph{Continuous velocity matching.}
Evaluating the velocity field only at the $N$ discrete solver nodes
$\tau_0,\ldots,\tau_{N-1}$ leaves the continuous intervals between nodes
unconstrained. Yet the teacher defines a velocity field across the full
continuous interval $\tau\in[0,1]$. To supervise the field across every
interval $[\tau_{n+1},\tau_n]$ without adding velocity queries per decision
relative to $N$ discrete nodes, we draw one independent interpolation fraction
$\alpha_n\sim\mathcal{U}(0,1)$ per Euler interval, constructing continuous
query times and linearly interpolated states along the recorded Euler polyline:
\begin{equation}
  \begin{aligned}
    \tilde{\tau}_n&=(1-\alpha_n)\tau_n+\alpha_n\tau_{n+1},\\
    \tilde{\x}_n&=(1-\alpha_n)\x_n+\alpha_n\x_{n+1}.
  \end{aligned}
  \label{eq:queries}
\end{equation}
Let $q_n=(\tilde{\x}_n,\tilde{\tau}_n)$ denote the $n$-th query. With $\sg$
indicating stop-gradient, the continuous velocity loss is
\begin{equation}
  \Lvel=\frac{1}{N}\sum_{n=0}^{N-1}
  \MSE\!\left(v_\theta(q_n\mid\obs),\sg\!\left[v_\psi(q_n\mid\obs)\right]\right).
  \label{eq:velocity}
\end{equation}
Note that $v_\psi(q_n\mid\obs)$ is the teacher's instantaneous field evaluated
at the interpolated state (\cref{fig:framework}b), which can differ from the
constant secant slope of the recorded Euler segment even on a teacher trace.
Querying along this piecewise-linear recorded trace requires no extra ODE
integration while keeping supervision anchored to the intermediate latent
neighborhoods traversed by the native sampler. Because $q_n$ is fixed data,
each term in \cref{eq:velocity} differentiates through one student forward
evaluation.

Drawing one uniform sample in each equal-length Euler interval serves two
purposes. First, let $\tilde{\x}(\tau)$ denote the continuous piecewise-linear
interpolation of $(\x_0,\ldots,\x_N)$ over $\tau\in[0,1]$, so that
$\tilde{\x}(\tilde{\tau}_n)=\tilde{\x}_n$. Conditional on the fixed decision
record $(\obs,\x_{0:N})$, because every interval has width $1/N$, the
expectation of \cref{eq:velocity} over $\{\alpha_n\}$ equals the exact
continuous time-averaged velocity discrepancy along the recorded polyline
$\tilde{\x}(\tau)$:
\begin{equation*}
  \begin{aligned}
    &\mathbb{E}_{\{\alpha_n\}}\!\left[\Lvel\mid\obs,\x_{0:N}\right]\\
    &\quad=\int_0^1 \MSE\!\Bigl(v_\theta(\tilde{\x}(\tau),\tau\mid\obs),\,
      \sg\!\left[v_\psi(\tilde{\x}(\tau),\tau\mid\obs)\right]\Bigr)\,d\tau.
  \end{aligned}
\end{equation*}
Second, whereas supervision at discrete nodes repeatedly constrains only $N$
fixed timestamps, sampling uniformly within every interval spans all $N$
intervals on every decision and exposes the student's velocity network
$v_\theta$ to continuous denoising times across $[0,1]$ using the same $N$
velocity queries. Over training, these off-grid queries regularize the velocity
field around the inference grid nodes, which \cref{eq:action} also evaluates
directly during full-chain integration.

\paragraph{Shared-noise full-chain action alignment.}
Because \cref{eq:velocity} evaluates both policies at shared intermediate
states, it does not penalize how local velocity errors accumulate into action
drift along the student's autonomous multi-step integration. To supervise the
executed action directly, we separately re-integrate both policies for $N$
steps from the same recorded observation $\obs$ and raw initial noise $\eps$
(\cref{fig:framework}c). Sharing $\eps$ pairs the two conditional trajectories
and removes variance from independent noise draws.
Let $\x_0^S=\x_0^T=\eps$, and let $\{\x_n^S\}_{n=0}^{N}$ and
$\{\x_n^T\}_{n=0}^{N}$ denote the independent Euler iterates generated by
$v_\theta$ and $v_\psi$ via \cref{eq:euler}. The terminal actions and action
alignment loss are
\begin{equation}
  \begin{aligned}
    \x_N^S&=\Phi_N(v_\theta,\eps\mid\obs),\\
    \x_N^T&=\Phi_N(v_\psi,\eps\mid\obs),\\
    \Lact&=\MSE\!\left(\x_N^S,\sg[\x_N^T]\right).
  \end{aligned}
  \label{eq:action}
\end{equation}
Even when the student produced the original rollout decision, we recompute
$\x_N^S$ with the current parameters $\theta$ so that gradients flow through
all $N$ Euler steps, capturing how earlier velocity updates shift subsequent
denoising states.

\paragraph{Joint objective.}
In a shared action coordinate system with common initial state
$\x_0^S=\x_0^T=\eps$, summing \cref{eq:euler} yields
\begin{equation}
  \x_N^S-\x_N^T=-\frac{1}{N}\sum_{n=0}^{N-1}
  \bigl(\mathbf{v}_n^S-\mathbf{v}_n^T\bigr),
  \label{eq:gap}
\end{equation}
where $\mathbf{v}_n^S=v_\theta(\x_n^S,\tau_n\mid\obs)$ and
$\mathbf{v}_n^T=v_\psi(\x_n^T,\tau_n\mid\obs)$ are evaluated along each
policy's own trajectory. \Cref{eq:gap} highlights why the two losses constrain
complementary aspects of generation. Because velocity errors of opposite sign
can cancel across the sum, matching $\x_N^S$ to $\x_N^T$ alone can leave
intermediate velocities poorly aligned; conversely, matching velocities at the
shared query points in \cref{eq:velocity} does not directly constrain the
diverging states $\x_n^S\neq\x_n^T$ reached during independent multi-step
integration. In short, $\Lvel$ enforces local field consistency at shared
continuous query states, whereas $\Lact$ enforces terminal action consistency
across independent integration paths and propagates gradients through the full
Euler chain. Each retained decision contributes the joint objective
\begin{equation}
  \mathcal{L}=\lambda_{\mathrm{vel}}\Lvel+\lambda_{\mathrm{act}}\Lact,
  \label{eq:joint}
\end{equation}
computed from the same rollout record without additional environment steps.

\subsection{Online Rollout and Decision Selection}
\label{sec:rollout}

During closed-loop distillation, online collection jointly determines three
quantities: which policy supplies the denoising trace in \cref{eq:queries},
which environment states the student visits, and what share of the training
pool comes from stalled attempts. FlowTether regulates these three factors with
two lightweight mechanisms (\cref{fig:framework}a).

\paragraph{Progressive teacher-decay alternating rollout.}
When an early student's behavior diverges from the teacher's, execution drift
can push the environment outside teacher-familiar states, where degraded
teacher targets destabilize updates and trap rollouts before later task stages.
At each control decision in zero-based round $r$, we independently select the
teacher with probability $p_r$ and the student with probability $1-p_r$,
decaying $p_r$ smoothly from an initial intervention probability
$p_0\in[0,1]$ to zero over $\Rdec>0$ rounds via a cosine schedule:
\begin{equation}
  p_r =
  \begin{cases}
    p_0 \cdot \dfrac{1+\cos(\pi r / \Rdec)}{2},
      & 0\le r<\Rdec,\\[4pt]
    0, & r\ge\Rdec.
  \end{cases}
  \label{eq:decay}
\end{equation}
Whichever policy is selected completes the entire $N$-step denoising trace for
that decision. Early teacher interventions help keep rollouts in recoverable
states toward later task stages while also supplying the teacher's own
denoising traces for \cref{eq:velocity}. For $r\ge\Rdec$, the student acts
autonomously and generates every trace while the frozen teacher continues
supplying both supervision targets.

\begin{table*}[t]
  \caption{\textbf{Main comparison on LIBERO and CALVIN ABC$\to$D.}
    Autonomous evaluation without teacher intervention, reporting LIBERO success rates in \% and CALVIN SR@1--5 in \% with average completed length out of 5. $^\dagger$Models trained from the same SFT initialization and teacher under a shared evaluation protocol; FastOPD reports its published LIBERO result under its own setup. Best SmolVLA result per scale in \textbf{bold}.}
  \label{tab:main}
  \vskip 0.08in
  \begin{center}
    \footnotesize
    \setlength{\tabcolsep}{2.2pt}
    \begin{tabular}{@{}l c ccccc cccccc@{}}
      \toprule
      & & \multicolumn{5}{c}{LIBERO Success Rate (\%)} & \multicolumn{6}{c}{CALVIN ABC$\to$D} \\
      \cmidrule(lr){3-7} \cmidrule(lr){8-13}
      Method & Params (Tot./Trn.) & Spat. & Obj. & Goal & Long & \textbf{Avg} & 1 & 2 & 3 & 4 & 5 & \textbf{Avg Len} \\
      \midrule
      $\pi_{0.5}$ (Frozen Teacher) & 3.35B / -- & 97.4 & 99.2 & 95.8 & 95.6 & 97.00 & 99.7 & 97.8 & 95.3 & 92.2 & 87.4 & 4.724 \\
      \midrule
      SmolVLA-0.24B (SFT)$^\dagger$ & 0.24B / 37M & 67.2 & 81.2 & 81.8 & 50.2 & 70.10 & 86.3 & 60.3 & 40.7 & 27.3 & 18.1 & 2.327 \\
      \quad + \textbf{FlowTether} & 0.24B / 37M & \textbf{95.2} & \textbf{99.2} & \textbf{95.4} & \textbf{88.6} & \textbf{94.60} & \textbf{98.3} & \textbf{92.6} & \textbf{84.3} & \textbf{76.7} & \textbf{68.4} & \textbf{4.203} \\
      \midrule
      FastOPD (SmolVLA-0.45B) \citep{oh2026fastopd} & 0.45B / -- & 83.6 & 96.8 & 87.2 & 59.6 & 81.80 & -- & -- & -- & -- & -- & -- \\
      SmolVLA-0.45B (SFT)$^\dagger$ & 0.45B / 100M & 75.8 & 89.8 & 91.0 & 68.0 & 81.15 & 83.1 & 62.8 & 46.7 & 34.7 & 26.1 & 2.534 \\
      \quad + Action-FM DAgger$^\dagger$ & 0.45B / 100M & 91.2 & 97.0 & 90.6 & 87.8 & 91.65 & 98.4 & 89.9 & 78.7 & 65.5 & 53.1 & 3.856 \\
      \quad + Velocity-Matching OPD$^\dagger$ & 0.45B / 100M & 92.8 & 96.2 & 92.2 & 88.4 & 92.40 & 70.9 & 50.2 & 36.3 & 27.5 & 18.3 & 2.032 \\
      \quad + \textbf{FlowTether} & 0.45B / 100M & \textbf{96.8} & \textbf{99.0} & \textbf{95.8} & \textbf{97.6} & \textbf{97.30} & \textbf{99.2} & \textbf{96.4} & \textbf{91.8} & \textbf{86.6} & \textbf{77.4} & \textbf{4.514} \\
      \bottomrule
    \end{tabular}
  \end{center}
  \vskip -0.16in
\end{table*}

\paragraph{Causal adaptive timeout-tail truncation.}
Timed-out attempts often spend many decisions repeating stalled motions near
the failure point, diluting the round's update pool with redundant states. We
regulate this per task segment, defined as the unit of task completion and
timeout evaluation, such as a single-task episode or one subtask in a
long-horizon chain. For a timed-out segment of task $g$ with length $L$ in
round $r$, we
retain only its first $\min(L,\bar L_r(g))$ decisions, where $\bar L_r(g)$ is
the ceiling of the mean length of successful segments for task $g$ across
strictly earlier rounds $0,\ldots,r-1$, while retaining all successful and
other non-timeout segments in full. If task $g$ has no prior successes,
$\bar L_r(g)$ falls back to the global mean successful length across all
tasks, and truncation is skipped before the first success occurs. This rule
preserves early instructive decisions of failed attempts, leaves rollout
execution unchanged, and remains strictly causal: successes in round $r$ first
influence truncation in round $r+1$.

\paragraph{Round update and deployment.}
After truncation, we shuffle the retained decisions exclusively from round $r$
and run minibatch updates minimizing \cref{eq:joint} before advancing to round
$r+1$ under \cref{eq:decay}; updating solely on the current round's pool keeps
optimization aligned with the student's live state distribution and avoids
stale trajectories from weaker earlier checkpoints. All evaluation and
deployment run the student's native $N$-step Euler sampler alone without
teacher intervention or auxiliary modules, incurring zero inference overhead.

\section{Experiments}
\label{sec:experiments}

\subsection{Experimental Setup}
\label{sec:exp_setup}

\paragraph{Models and benchmarks.}
In simulation, we distill a frozen 3.35B $\pi_{0.5}$ teacher into
SmolVLA-0.45B and SmolVLA-0.24B, updating only each student's action expert
while freezing its vision-language backbone; parameter counts appear in
\cref{tab:main}. Policies predict 50-step action chunks executing a 10-step
prefix with $N=10$ Euler steps on LIBERO \citep{liu2023libero}, and 5-step
chunks executed in full with $N=5$ Euler steps on CALVIN
\citep{mees2022calvin}. All policies are evaluated autonomously without teacher
intervention on all 40 LIBERO tasks over 50 initial states per task, totaling
2,000 episodes, and on 1,000 five-subtask chains in unseen CALVIN-D, with all
CALVIN online rollouts collected strictly in environments A, B, and C. For each
method, we select the best checkpoint from periodic evaluations and report its
score on the full benchmark.

\paragraph{Training and baselines.}
By default, simulation FlowTether runs train for 300 online rounds with
$\Rdec=50$, $p_0=0.5$, $\lambda_{\mathrm{vel}}=\lambda_{\mathrm{act}}=1$, and
$K=N$ stratified continuous velocity queries per decision, collecting 40 LIBERO
episodes or 30 CALVIN chains per round; ablations vary only the targeted
component. Each round performs one shuffled epoch over its retained pool using
AdamW at batch size 64 with a cosine learning rate from $5\times 10^{-5}$ to
$2.5\times 10^{-6}$ after 10 warmup rounds. We compare against three online
baselines: FastOPD \citep{oh2026fastopd}, using its published LIBERO results,
and two single-teacher baselines reproduced from the same SFT initialization
under standard on-policy student rollouts: Action-FM DAgger
\citep{ross2011reduction}, which trains the student on teacher terminal actions
via conditional flow matching, and Velocity-Matching OPD
\citep{ni2026multiteacher,lv2026vlamopd}, which matches teacher velocities at
the discrete Euler nodes.

\subsection{Main Results}
\label{sec:exp_main}

FlowTether closes the gap to the 3.35B frozen $\pi_{0.5}$ teacher while
updating only the 100M action expert (\cref{tab:main}). On LIBERO,
SmolVLA-0.45B rises from 81.15\% to 97.30\%, matching the 97.00\% teacher. On
unseen CALVIN-D, average completed subtasks jump from 2.534 to 4.514,
recovering 95.6\% of the teacher's 4.724 length and nearly tripling 5-subtask
completion. Across both benchmarks, gains concentrate on the longest horizons,
such as $+29.6$\,pp on LIBERO-Long and $+51.3$\,pp on CALVIN SR@5, where small
per-step execution errors compound into unrecoverable states under SFT.

FlowTether outperforms all baselines on both benchmarks, and the two
reproduced online baselines fail in opposite ways that reflect the two loops
of nested drift. On LIBERO, FlowTether leads both reproduced baselines by
roughly 5\,pp overall and over 9\,pp on LIBERO-Long while substantially
surpassing FastOPD. On CALVIN-D, five chained subtasks expose the structural
weakness of single-scale supervision: although Velocity-Matching OPD improves over
SFT on single-stage LIBERO tasks at 92.40\%, it collapses to 2.032 on
CALVIN-D, below the 2.534 SFT starting point, because unconstrained
integration drift and unguided early rollouts drive trajectories into
off-distribution states where noisy teacher velocity targets corrupt the SFT
prior. Action-FM DAgger avoids this collapse by anchoring terminal
actions directly, yet plateaus at 3.856 because black-box action targets
discard the teacher's dense intermediate velocity-field geometry.
\Cref{sec:exp_ablations} isolates each FlowTether component under a strictly
matched optimizer and rollout protocol.

The same framework transfers to SmolVLA-0.24B, whose 37M trainable action
expert is roughly 1\% of the 3.35B teacher's size. Starting from a steep SFT
deficit of 70.10\% on LIBERO and 2.327 on CALVIN-D, FlowTether lifts
SmolVLA-0.24B to 94.60\% and 4.203, recovering 89.0\% of teacher performance
on CALVIN-D and surpassing both larger 0.45B online baselines. This indicates
that compact SFT students are bottlenecked primarily by closed-loop drift
rather than action-expert capacity.

\subsection{Ablations}
\label{sec:exp_ablations}

\begin{table}[t]
  \caption{\textbf{Inner-loop supervision ablation on SmolVLA-0.45B (LIBERO).}
    Outer-loop regulation is fixed across variants. FlowTether combines $K=10$
    stratified continuous velocity queries with $\Lact$; Cont.\ $K=1$ draws one
    uniform query over $\tau\in[0,1]$ per decision, and Grid $K=10$ queries the
    $N=10$ discrete Euler nodes. Best per column in \textbf{bold}.}
  \label{tab:inner_ablation}
  \vskip 0.04in
  \begin{center}
    \scriptsize
    \setlength{\tabcolsep}{4.8pt}
    \begin{tabular}{@{}l ccccc@{}}
      \toprule
      Variant & Spat. & Obj. & Goal & Long & \textbf{Avg} \\
      \midrule
      \textbf{FlowTether} & \textbf{96.8} & 99.0 & 95.8 & \textbf{97.6} & \textbf{97.30} \\
      Cont.\ $K{=}1$ & 96.6 & 99.0 & \textbf{97.6} & 93.6 & 96.70 \\
      Grid $K{=}10$ & 95.4 & \textbf{99.6} & 94.8 & 94.8 & 96.15 \\
      $\Lvel$ only & 95.4 & 98.2 & 95.4 & 90.6 & 94.90 \\
      $\Lact$ only & 94.0 & 98.8 & 95.0 & 96.2 & 96.00 \\
      \bottomrule
    \end{tabular}
  \end{center}
  \vskip -0.16in
\end{table}

\begin{figure*}[t]
  \centering
  \begin{minipage}{\textwidth}
    \centering
    \makeatletter\def\@captype{table}\makeatother
    \caption{\textbf{Outer-loop regulation summary on SmolVLA-0.24B (CALVIN ABC$\to$D, 300 rounds).}
      Early Len is mean $n=100$ length over rounds 1--50
      (\cref{fig:outer_ablation}b), Fail\,\% is 300-round timed-out decision
      share, Upd./Time are total updates and training hours, and Avg Len is
      full $n=1000$ CALVIN-D score. Best in \textbf{bold}.}
    \label{tab:outer_ablation}
    \vskip 0.03in
    \scriptsize
    \setlength{\tabcolsep}{7.5pt}
    \begin{tabular}{@{}l ccccc@{}}
      \toprule
      Variant & Early Len$\uparrow$ & Fail\,\%$\downarrow$ & Upd.$\downarrow$ & Time\,(h)$\downarrow$ & Avg Len$\uparrow$ \\
      \midrule
      \textbf{FlowTether} & \textbf{1.87} & \textbf{16.2} & 8.3k & 29.8 & \textbf{4.203} \\
      No Decay & 1.06 & 22.7 & \textbf{8.1k} & \textbf{29.5} & 4.091 \\
      No Trunc. & 1.61 & 45.5 & 13.6k & 38.4 & 4.115 \\
      Neither & 1.30 & 51.4 & 13.8k & 37.3 & 4.102 \\
      \bottomrule
    \end{tabular}
  \end{minipage}
  \vskip 0.08in
  \includegraphics[width=0.83\textwidth]{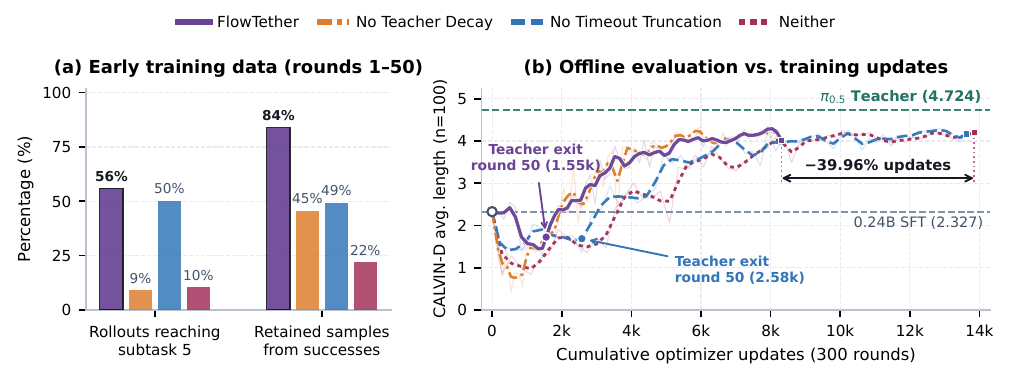}
  \vskip -0.04in
  \caption{\textbf{Outer-loop regulation on SmolVLA-0.24B (CALVIN ABC$\to$D).}
    (a) Subtask-5 reachability and retained success-sample share over rounds
    1--50.
    (b) Learning curves evaluated every 5 rounds ($n=100$) with 3-point
    smoothing over faint raw traces; open circles mark SFT, squares mark round
    300, dots mark teacher exit, and dashed lines denote full $n=1000$
    references.}
  \label{fig:outer_ablation}
  \vskip -0.06in
\end{figure*}

We isolate inner-loop supervision on SmolVLA-0.45B LIBERO, where 10-step
integration governs manipulation precision, and test outer-loop regulation on
SmolVLA-0.24B CALVIN to evaluate its effectiveness under the harder regime of
a weaker student and five-subtask chains (\cref{tab:inner_ablation,tab:outer_ablation}).

Removing either inner-loop scale degrades LIBERO performance in an asymmetric
pattern (\cref{tab:inner_ablation}). Dropping full-chain action alignment leaves
$\Lvel$ only and causes a sharp $-7.0$\,pp drop specifically on LIBERO-Long,
from 97.6\% to 90.6\%, because unchecked local integration errors accumulate
most severely across extended manipulation horizons. Dropping continuous
velocity matching leaves $\Lact$ only and lowers every suite to 96.00\%
overall, showing that terminal action supervision alone under-constrains the
underlying velocity field. Comparing query distributions reveals that temporal
coverage across continuous $\tau\in[0,1]$ matters more than query count:
discrete Grid $K=10$ adds just 0.15\,pp over $\Lact$ only at 96.15\%, whereas
even a single off-grid query at Cont.\ $K=1$ reaches 96.70\%, and stratifying
across all $N$ intervals supplies the remaining long-horizon gain. With prefix
KV-cache reuse across queries, adding full-chain $\Lact$ and $N$-interval
continuous queries increases 300-round LIBERO training time by only 14\% over
$\Lvel$ only, from 13.7\,h to 15.6\,h, and by 3\% over Grid $K=10$ at 15.1\,h.

The $2\times 2$ CALVIN study shows that the two outer-loop mechanisms operate
as a producer--filter pair rather than independent add-ons
(\cref{tab:outer_ablation}, \cref{fig:outer_ablation}). Timeout truncation acts as
a sample filter that more than halves failed-decision share and cuts total
optimizer updates by 39.96\% relative to Neither, from 13,846 to 8,313, reducing
training time by roughly 20\% (\cref{fig:outer_ablation}b). However, applying
truncation without teacher decay in No Decay deepens the early dip
(\cref{fig:outer_ablation}b) because filtering out stalled tails leaves a
sparse update pool when initial rollouts rarely succeed. Teacher decay supplies
those recoverable trajectories, raising Subtask-5 reachability over $5\times$
during rounds 1--50 from 9\%--10\% to 50\%--56\% (\cref{fig:outer_ablation}a)
and curbing regression below SFT. Combined, FlowTether raises retained
success-sample share to 84\% and cuts updates by nearly 40\% while
achieving the highest autonomous score at 4.203. Even in Neither at 4.102, the
0.24B student equipped with FlowTether's dual-scale inner loop still beats
both larger 0.45B online baselines in \cref{tab:main}, confirming that
inner-loop alignment drives the primary accuracy gain while outer-loop
regulation stabilizes early learning and cuts wasted compute.

\subsection{Mechanistic Diagnostics and Deployment Efficiency}
\label{sec:exp_diagnostics}

\begin{figure*}[t]
  \centering
  \includegraphics[width=0.84\textwidth]{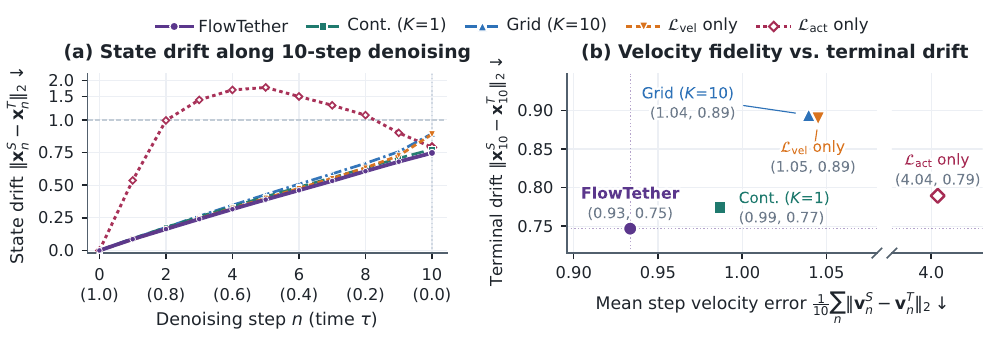}
  \vskip -0.04in
  \caption{\textbf{Inner-loop diagnostics on SmolVLA-0.45B (LIBERO).}
    Native 10-step autonomous integration across 128 sampled
    LIBERO observations in physical coordinates over the flattened $10\times 7$
    executed prefix.
    (a) State drift $\|\mathbf{x}_n^S-\mathbf{x}_n^T\|_2$ along denoising
    steps $n=0,\ldots,10$, using a linear y-scale below $1.0$ and logarithmic
    above.
    (b) Mean per-step velocity error versus terminal action drift
    $\|\mathbf{x}_{10}^S-\mathbf{x}_{10}^T\|_2$ across all five
    \cref{tab:inner_ablation} ablations.}
  \label{fig:inner_diag}
  \vskip -0.12in
\end{figure*}

\begin{table}[b]
  \caption{\textbf{RTX 4090 inference efficiency.}
    Peak VRAM and median latency in \texttt{bf16} at batch size 1 with prefix
    KV caching.}
  \label{tab:efficiency}
  \vskip 0.08in
  \begin{center}
    \scriptsize
    \setlength{\tabcolsep}{3.6pt}
    \begin{tabular}{@{}l c cccc@{}}
      \toprule
      & & \multicolumn{4}{c}{Median Latency (ms)$\downarrow$} \\
      \cmidrule(lr){3-6}
      Model & VRAM (GiB)$\downarrow$ & $N{=}1$ & $N{=}2$ & $N{=}5$ & $N{=}10$ \\
      \midrule
      $\pi_{0.5}$ (3.35B) & 9.78 (1.0$\times$) & 65.7 & 77.2 & 112.9 & 169.6 \\
      SmolVLA-0.45B & 1.27 (7.7$\times$) & 35.5 & 47.9 & 83.3 & 143.6 \\
      SmolVLA-0.24B & \textbf{0.51 (19.2$\times$)} & \textbf{33.8} & \textbf{45.1} & \textbf{79.8} & \textbf{134.7} \\
      \bottomrule
    \end{tabular}
  \end{center}
  \vskip -0.16in
\end{table}

To explain the LIBERO ablation gaps in \cref{tab:inner_ablation}, we compare each
distilled student's autonomous 10-step denoising trajectory against the frozen
teacher (\cref{fig:inner_diag}). Tracking state divergence
$\|\mathbf{x}_n^S-\mathbf{x}_n^T\|_2$ across denoising steps
(\cref{fig:inner_diag}a) exposes cross-step cancellation in $\Lact$ only: its
trajectory bows away from the teacher to a mid-trajectory peak of 1.76 at
$n=5$ before bending back to 0.79 at $n=10$. In the two-scale error plane
(\cref{fig:inner_diag}b), this curved path incurs $4.3\times$ higher mean
velocity error at 4.04 versus 0.93 for FlowTether despite its 0.79 terminal
error. Conversely, $\Lvel$ only and Grid $K=10$ avoid mid-trajectory
overshoot but accumulate higher terminal drift, both reaching 0.89 at
velocity errors of 1.05 and 1.04. Off-grid continuous supervision breaks
this trade-off: Cont.\ $K=1$ lowers both errors to $(0.99, 0.77)$, and
FlowTether strictly dominates every ablated variant on both axes at
$(0.93, 0.75)$.

This mid-trajectory distortion shows up immediately when we reduce the
inference step count on LIBERO-Long without retraining. Reducing steps below
$N=10$ breaks the 10-step error cancellation of $\Lact$ only, collapsing its
success rate from 96.2\% at $N=10$ to 0.0\%--23.4\% for $N\le 5$. By contrast,
FlowTether's teacher-aligned velocity field retains 95.6\% at $N=2$, matching
the native 10-step $\pi_{0.5}$ teacher without architectural changes.

Preserving the student's native architecture and sampler yields zero
deployment overhead (\cref{tab:efficiency}). On an RTX 4090, SmolVLA-0.45B uses
1.27\,GiB peak VRAM and SmolVLA-0.24B uses 0.51\,GiB, reducing memory by
$7.7\times$ and $19.2\times$ relative to the 9.78\,GiB $\pi_{0.5}$ teacher,
while running $1.18\times$ and $1.26\times$ faster at matched $N=10$.
Reducing to $N=2$ steps without retraining runs SmolVLA-0.45B in 47.9\,ms,
$3.54\times$ faster than native 10-step $\pi_{0.5}$ while preserving 95.6\%
LIBERO-Long success.

\subsection{Real-World Manipulation}
\label{sec:exp_realworld}

\begin{figure}[t]
  \centering
  \includegraphics[width=0.91\columnwidth]{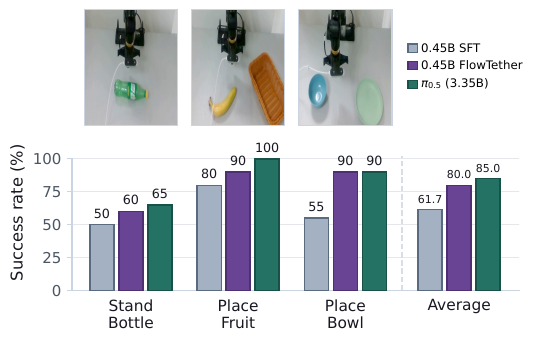}
  \vskip -0.04in
  \caption{\textbf{Real-world evaluation on an AgileX Piper arm.}
    Paired autonomous success rates across three tabletop manipulation tasks
    over 20 matched initial poses per task, totaling 60 trials per model,
    comparing SmolVLA-0.45B SFT, FlowTether, and the frozen 3.35B $\pi_{0.5}$
    teacher.}
  \label{fig:realworld}
  \vskip -0.10in
\end{figure}

To verify physical transfer, we evaluate FlowTether on an AgileX Piper 6-DoF
manipulator equipped with third-person and wrist-mounted D435i cameras
(\cref{fig:realworld}). Both $\pi_{0.5}$ and SmolVLA-0.45B start from SFT on
270 shared demonstrations across three tabletop tasks: \emph{Stand Bottle
Upright}, \emph{Place Fruit in Basket}, and \emph{Place Bowl on Plate}.
Using 50-step action chunks with a 35-step executed prefix and $N=10$ Euler
steps, FlowTether distills purely online for 10 rounds with timeout-tail
truncation and decayed teacher intervention at $p_0=0.25$ and $\Rdec=2$,
collecting 4 trajectories per task per round with roughly 5\,min of GPU
training per round on one RTX 4090. Because physical collection yields far fewer trajectories per
round than simulation, we reuse recent online rounds for stable updates and
unfreeze the top four vision layers for real-camera adaptation. We evaluate all
three policies autonomously on 20 held-out poses per task aligned via
initial-frame overlay.

Across all 60 paired trials, FlowTether lifts SmolVLA-0.45B from 61.7\% to
80.0\%, a $+18.3$\,pp gain over $+14$/$-3$ paired poses with exact two-sided
McNemar $p$-value $= 0.0127$, recovering 78.6\% of the gap to the 85.0\%
$\pi_{0.5}$ teacher (\cref{fig:realworld}).
Behaviorally, SFT fails heavily through contact-boundary stalling and
timeouts, reaching the step limit on 12/60 trials and struggling most on the
precision-sensitive \emph{Place Bowl} task where slight misalignment leaves
the arm hesitant near the plate rim. FlowTether cuts timeouts sixfold to 2/60
and delivers its largest gain on \emph{Place Bowl}, rising $+35$\,pp from 55\%
to 90\% while improving all three tasks. Matching the teacher on both \emph{Place Bowl} and total timeouts, these
results show that tethering multi-step denoising and truncating stalled tails
suppress closed-loop drift on physical hardware as well as in simulation.

\section{Conclusion}
\label{sec:conclusion}

We presented FlowTether, an online policy distillation framework that counters
nested drift in flow-matching VLAs without altering the student architecture or
native sampler. Pairing continuous off-grid velocity matching with shared-noise
full-chain action alignment prevents both accumulated drift and cross-step
cancellation, while cosine-decayed teacher intervention and causal timeout-tail
truncation stabilize early rollouts and cut wasted updates. Across LIBERO,
unseen CALVIN-D, and real-world AgileX Piper tasks, FlowTether closes most of
the gap to a 3.35B teacher across student scales with zero deployment overhead
and optional step reduction.

\bibliography{references}
\bibliographystyle{preprint}

\end{document}